\documentclass[11pt]{article}

\usepackage[final]{acl}
\usepackage{times}
\usepackage{latexsym}

\usepackage[T1]{fontenc}

\usepackage[utf8]{inputenc}

\usepackage{microtype}

\usepackage{inconsolata}

\usepackage{graphicx}
\usepackage{tipa}
\usepackage{adjustbox}
\usepackage{microtype}
\usepackage{multirow}
\usepackage{booktabs}
\usepackage{inconsolata}
\usepackage{amsmath}
\usepackage{tikz}
\usepackage{subcaption}
\usepackage{xcolor}
\definecolor{NavyBlue}{RGB}{0,70,140}
\usetikzlibrary{matrix,positioning,fit,backgrounds}
\usepackage{pifont} 
\usepackage[english,bidi=default]{babel} 
\babelfont{rm}[Extension=.otf,UprightFont=*-Regular,BoldFont=*-Bold,ItalicFont=*-Italic,BoldItalicFont=*-BoldItalic]{TeXGyreTermesX} 
\babelprovide[import]{bengali}
\babelfont[*bengali]{rm}[Path=fonts/,Extension=.ttf,UprightFont=*-Regular,BoldFont=*-Bold]{NotoSerifBengali}
\newcommand{\bn}[1]{\foreignlanguage{bengali}{#1}}
\newfontfamily\bengalifont[
  Script=Bengali,
  Scale=1.05,
  Path=fonts/,
  Extension=.ttf,
  UprightFont=*-Regular,
  BoldFont=*-Bold
]{NotoSerifBengali}

\title{Recoverability Is Not Rule Learning: A Diagnostic Framework for Phonological Probing of Speech SSL Models}

\author{
  \textbf{Sneha Ray Barman}\textsuperscript{1},
  \textbf{Neeraj Kumar Sharma}\textsuperscript{1,2},
  \textbf{Shakuntala Mahanta}\textsuperscript{1,3}
\\
  \textsuperscript{1}Centre for Linguistic Science \& Technology,
  \textsuperscript{2}Mehta Family School of Data Science \& AI,
\\
  \textsuperscript{3}Department of Humanities \& Social Sciences
 \\ Indian Institute of Technology Guwahati, India
\\
  \texttt{\{sneha.barman, neerajs, smahanta\}@iitg.ac.in}
}
\begin{document}
\maketitle
\begin{abstract}

High probe performance is often taken as evidence that speech representations encode linguistic structure, but recoverability alone cannot establish that a productive phonological process has been learned. We examine this distinction using Assamese advanced tongue root (ATR) vowel harmony and four frozen self-supervised speech models (S3Ms) (XLS-R-300m, MMS-300m, wav2vec2-large, and HuBERT-large). We propose a diagnostic framework that separates acoustic recoverability, reconstruction from surface vowel composition, and process-level encoding. In human speech, the ATR category of individual vowels is recoverable from all models (83.6–86.3\% accuracy), compared with 79.7\% for an MFCC baseline. Word-level harmony type is also recoverable with nearly identical mean accuracy in multilingual and English-only models. However, harmony status can be reconstructed from constituent vowel predictions at comparable accuracy. Masking the target vowel before encoding shows that some ATR information is recoverable from the surrounding vowels, but a target-free symbolic classifier does at least as well, and the representations show no reliable directional asymmetry. In synthetic speech, ATR is highly recoverable within each TTS system, whereas human-to-TTS transfer is weaker for both S3M and MFCC representations. Replacing an intervening vowel with the blocker /\textscripta/ lowers [+ATR] probability in Assamese and Bengali but not consistently in English. The results show strong recoverability without clear evidence of a productive harmony process and motivate a stricter interpretation of phonological probing results.
\end{abstract}

\section{Introduction}

Self-supervised speech models (S3Ms) have achieved strong competence on a wide range of speech and language tasks without requiring labeled training data \citep{survey_SSL, linguistic_structure_SSL_manning, baevski_wav2vec2_2020, hsu2021HuBERT, chen2022wavlm,mohamed_etal_SSL_review}. A growing body of interpretability research has shown that these models develop internal representations that correlate with phonetic and phonological categories, such as phoneme identity, place and manner of articulation, voicing, aspiration, and vowel-quality distinctions \citep{pasad2021layer,pasad2024self,english2022domain,english2023discovering,martin_aspiration,decristofaro2025evaluatingrepresentationvowelswav2vec}. These findings have made S3Ms attractive not only as application-focused models, but also as objects of linguistic interpretation.

However, interpreting probing results remains difficult. A classifier may recover a phonological label from a model's representation even when the model has not organized that information in a linguistically meaningful way \citep{belinkov-2022-probing,niu-etal-2022-bert}. This problem is acute for speech, where phonological categories often correlate with local acoustic cues, and high probing accuracy may reflect acoustic recoverability rather than process-level knowledge.

\subsection{Vowel Harmony as a Test Case}

In this paper, we use Assamese advanced tongue root (ATR) vowel harmony as a test case and propose a diagnostic framework that distinguishes phonological recoverability from process-level encoding in self-supervised speech models (\S~\ref{sec:methodology}).

ATR, a binary distinctive feature, distinguishes vowels produced with the tongue root advanced ([+ATR]: /i,e,o,u/) from those produced with the tongue root retracted ([-ATR]: /\textepsilon, \textopeno, \textupsilon, \textscripta/). The ATR contrast has well-established acoustic correlates, mainly the first formant frequency (F1), alongside secondary correlates such as the second formant frequency (F2), F1 bandwidth (B1), and spectral properties, but these vary from language to language \cite{hess1992,starwalt2008}. As no single acoustic cue captures the contrast, we compare the S3M probes with both an F1-only baseline and a richer 39-D MFCC acoustic baseline (\S\ref{sec:baselines}). Phonologically, ATR harmony systems exhibit cross-height harmony effects whereby high vowels can trigger harmony of non-high vowels \cite{rose2018atr}.  

Assamese, an Indo-Aryan language spoken by approximately 15 million speakers in northeastern India \cite{census_2011}, implements a long-distance iterative ATR harmony system with three defining properties \cite{mahanta_directionality_2007,mahanta_directionality_2008}: (i) rightmost [+high,+ATR] vowels [i,u] in a suffix trigger harmony on all preceding [-ATR] vowels [\textupsilon,\textepsilon,\textopeno] of a root word, (ii) the [+low, -ATR] vowel /\textscripta/ blocks the harmony spreading, and (iii) harmony applies iteratively from right-to-left direction (regressive), spanning multiple syllables. Table \ref{tab:assamese_examples} illustrates these patterns. 

\begin{table}[!ht]
  \centering
  \small
  \begin{tabular}{lll p{0.3\columnwidth}}
    \toprule
    \textbf{Stem} & \textbf{Suffix} & \textbf{Surface} & \textbf{Word type} \\
    \midrule
    dil\textepsilon   & -i & dilei & harmonized\\
    nokoril\textepsilon & -u & nokorileu & harmonized\\
    g\textopeno r\textopeno m  & -\textopeno t & g\textopeno r\textopeno m\textopeno t & harmonized (no trigger) \\
    b\textepsilon p\textscripta r & -i & b\textepsilon p\textscripta ri & non-harmonized; blocked by /\textscripta/\\
    \bottomrule
  \end{tabular}
\caption{Example Assamese words from the dataset showing harmonized and non-harmonized word types.}
\label{tab:assamese_examples}
\end{table}

\subsection{Current Study}

We evaluate the \texttt{Large} variants of four frozen S3Ms: two multilingual models, \textit{wav2vec2-XLS-R-300m} \cite{xlsr-300m} and \textit{MMS-300m} \cite{mms300m_pratap2024scaling}, and two English-only models, \textit{wav2vec2} (w2v2) \cite{baevski_wav2vec2_2020} and \textit{HuBERT} \cite{hsu2021HuBERT}. The multilingual models allow us to examine whether broad multilingual pretraining is associated with greater recoverability of ATR and harmony-related structure. The English-only models provide a comparison of whether such recoverability depends on exposure to harmony-bearing languages. They do not control for ATR-relevant acoustics, because general vowel-quality cues, such as F1, remain available across models. 

The analysis comprises three experiments. Experiment 1 tests whether vowel-level ATR category and word-level harmony status are linearly recoverable from human Assamese speech representations across model layers. Experiment 2 evaluates whether the recovered ATR information exhibits additional contextual structure through pre-encoding target masking, directionality, distance sensitivity, and a target-free symbolic control. Experiment 3 examines ATR recoverability and cross-domain stability in Assamese, Bengali, and English synthetic nonwords, contrasting within-TTS decoding with transfer from human Assamese, and tests a matched /\textscripta/ blocker manipulation. Overall, the experiments move from direct recoverability to process compatibility and cross-domain stability.

The central research question is whether S3M representations exhibit structural properties expected of Assamese harmony beyond what can be explained by acoustic cues and the surface vowel composition of the input. ATR category and word-level harmony status are recoverable across all four models, although the stronger acoustic and surface-composition controls substantially constrain their interpretation. Pre-encoding masking shows that ATR information remains recoverable from surrounding vowels, but directionality is inconclusive and the distance results do not support a consistent monotonic decline. Within-TTS decoding is high, including in English, whereas human-to-TTS transfer is weaker and varies across models and synthesis systems. However, the MFCC transfer control shows that domain shift also contributes to this degradation. The blocker manipulation shifts target representations in Assamese and Bengali but not English synthetic speech, which we cannot separate from how the TTS systems realized the targets. These results establish robust recoverability but do not provide positive evidence that the representations encode Assamese vowel harmony as a productive phonological process.\footnote{Data and code are available at: \href{https://github.com/snehagitrep/Recoverability_NOT_rule_learning_EACL27.git}{https://github.com/snehagitrep/Recoverability\_NOT\_rule\_learning\_EACL27.git.}}

\subsection{Interpretive Framework}
\label{sec:framework}

\begin{figure*}
    \centering
    \includegraphics[width=\linewidth]{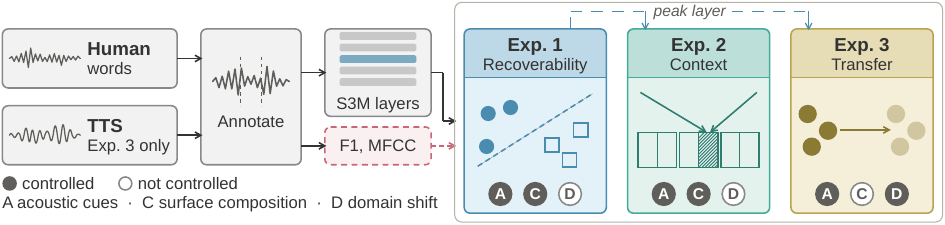}
    \caption{Evaluation pipeline. Vowel-level ATR and word-level harmony-status labels are probed from frozen S3M representations (Exp.~1); contextual ATR information is tested by masking the target vowel before encoding (Exp.~2); and human speech-trained probes are applied to synthetic nonwords, including matched /\textscripta/ blocker pairs (Exp.~3). Exps.~2 and~3 use each model's peak ATR layer from Exp.~1. Filled chips mark the alternative explanations each experiment controls for: acoustic cues (A), surface vowel composition (C), and domain shift (D). Evidence for process encoding requires a process-specific pattern that survives these controls.}
    \label{fig:pipeline}
\end{figure*}

We organize our interpretation around three accounts that make different predictions for each experiment (Figure \ref{fig:pipeline}).

\paragraph{Acoustic recoverability.} ATR has reliable local acoustic correlates, with F1 being the most consistent one. A representation that preserves these cues may support high vowel-level ATR classification without encoding the harmony process itself. We therefore compare S3M performance against both an F1-only baseline and a 39-D MFCC baseline, which captures a broader range of acoustic information.

\paragraph{Surface vowel composition.} In this paper, \textit{harmonized} words contain only vowels from one ATR category (either all [+ATR] or all [-ATR]), whereas \textit{non-harmonized} words contain vowels from both ATR categories. If individual vowel categories are recoverable, word-level harmony status and some cross-vowel predictability may be reconstructable from the surface vowel composition of the observed word, without requiring any harmony-specific knowledge. This hypothesis predicts above-baseline performance, including in models without exposure to harmony-bearing languages, but does not predict sensitivity to the direction or trigger conditions of Assamese harmony. We also test this account by reconstructing word-level harmony from out-of-fold vowel predictions and by evaluating a target-free symbolic classifier based only on non-target vowel and positional information.

\paragraph{Phonological process encoding.} Evidence for process-level encoding requires the recoverable information to behave in ways specifically predicted by Assamese harmony. The representations should exhibit a regressive contextual advantage and sensitivity to the identity of [+ATR] triggers beyond the relevant baselines. They should also retain predictive information across non-adjacent vowels. Distance decay alone is not decisive, because it may arise from either process encoding or locality-sensitive contextual prediction. A domain-general representation should also remain comparatively stable when probes trained on human Assamese are applied to synthetic nonwords. These diagnostics constrain the process account only when their patterns cannot be explained by acoustic recoverability, surface vowel composition, or domain effects.

\section{Related Work}
\label{sec:background}

\subsection{Probing Methodology and Its Limits}

Probing classifiers are standard tools for testing whether a specific linguistic property is encoded in a frozen neural representation \cite{belinkov-2022-probing}. However, a probe may exploit incidental correlations or shallow acoustic cues rather than genuine linguistic structure, and a model may encode a property without organizing its representations around it \cite{hewitt-liang-2019-designing, niu-etal-2022-bert}.

\citet{hewitt-liang-2019-designing} proposed \textit{selectivity}, which compares performance on a linguistic task with performance on a control task using arbitrary labels. We adopt this general logic in Experiment 1 (\S\ref{sec:baselines}) using a shuffled-label permutation control. ATR labels are shuffled across tokens within each lexeme, and performance is compared with the true-label condition. This tests whether probe accuracy depends on the actual ATR labels rather than arbitrary assignments. However, a large control gap may still reflect recoverable acoustic information rather than process-level phonological structure. We therefore add diagnostics that test whether the recovered information behaves as Assamese harmony predicts.

\subsection{Phonological Structure in S3Ms}

Phonological processes are not reducible to acoustic patterns. They involve structured generalizations over underlying linguistic representations, even when they are phonetically grounded \cite{chomsky_sound_1968,cohn2007phonetics}. This distinction is particularly relevant to vowel harmony, where phonetically grounded patterns are governed by language-specific structural
conditions. Unlike local segmental patterns such as assimilation or aspiration, vowel harmony requires sensitivity to multiple interacting constraints, such as directionality, trigger identity, and iterative spreading \cite{archangeli_harmony_2007,rose2011harmony}. 

Prior S3M interpretability studies have identified a broad layerwise tendency. Lower layers often preserve more acoustic-phonetic detail, intermediate layers make phonological contrasts accessible, and higher layers encode more contextual or lexical information \cite{pasad2021layer,pasad2024self,choi2024self}. Related patterns have been reported for voicing, place, and manner of articulation \cite{english2022domain,english2023discovering,english2024searching}, aspiration \cite{martin_aspiration}, and vowel quality \cite{decristofaro2025evaluatingrepresentationvowelswav2vec}. Much of this work focuses on local segmental information that is closely related to the acoustic realization of individual sounds.

Vowel harmony is a non-local process sensitive to relationships between non-adjacent segments. \citet{english2024searching} used probing and association-rule mining to examine how phonetic features are organized in wav2vec 2.0 representations. Similarly, \citet{gauthier-etal-2025-emergent} found a global linear geometry across English inflections that tracked regular distributional relationships rather than cleanly separated phonological or morphological units. These findings show that representational organization and productive generalization need not coincide. The present study extends this question to a long-distance iterative harmony system. Acoustic recoverability and process-level encoding make different predictions for contextual information, directionality, distance sensitivity, blocker sensitivity, and cross-domain generalization.\footnote{We use \textit{phonological rule learning} to refer to the acquisition of a productive, structure-sensitive process that applies directionally, is sensitive to trigger identity, extends across non-adjacent segments, and generalizes beyond observed lexical forms.}

\section{Experimental Setup} \label{sec:methodology}

\subsection{Models}

All four models are used as frozen feature extractors and share the same encoder architecture: a 7-layer convolutional neural network followed by 24 transformer layers, each with 1024-dimensional hidden states. Both XLS-R-300m \cite{xlsr-300m} and MMS-300m \cite{mms300m_pratap2024scaling} were pretrained on multilingual corpora. The XLS-R-300m training data include approximately 179 hours of Assamese and 100 hours of Bengali. Assamese and Bengali are also included in MMS pretraining, although per-language hours are not reported. w2v2 \cite{baevski_wav2vec2_2020} and HuBERT-large \cite{hsu2021HuBERT} were pretrained on English-language Libri-Light speech. They therefore provide an English-only comparison rather than a control for ATR-relevant acoustics.

\subsection{Human Assamese Data}

We use the speech corpus introduced by \citet{fiwgan_interspeech_2024}, which contains recordings of 82 unique Assamese words from 14 native speakers of the Upper Assam variety (8 female, 6 male; ages 19--35). All recordings were downsampled to 16 kHz and manually segmented and annotated in Praat \citep{boersma_praat_2009} before representation extraction. Each vowel interval was annotated with its IPA identity and ATR category ([+ATR] or [-ATR]). Each word was labeled as \textit{harmonized} or \textit{non-harmonized} following established descriptions of Assamese vowel harmony \citep{mahanta_directionality_2007,mahanta_directionality_2008,mahanta_assamese_2012}. Harmonized words contain vowels that agree in ATR, whereas non-harmonized words contain vowels from both ATR categories. \footnote{We use these terms as operational labels for the surface vowel pattern of the observed word. The distinction does not imply that the word-level classifier directly identifies whether an active harmony derivation occurred.} After excluding tokens with recording errors or background noise, the final dataset comprises 4689 word tokens (2304 harmonized and 2385 non-harmonized) with 8089 [+ATR] and 6359 [-ATR] monophthong vowel tokens. Midpoint F1 was extracted from each vowel interval using a Praat script and used for the acoustic baselines described in \S\ref{sec:baselines}. 

\subsection{Synthetic Nonword Data}

The synthetic nonword corpus is designed to test whether representational patterns extend beyond the original human-speech wordlist. The inventory contains 192 nonword types per language. Items are constructed across four factors: vowel series (front /i, e, \textepsilon/ vs back /u, o, \textopeno/),  target--rightmost-vowel distance (distance = 1 when V1CV2, distance = 2 when V1CV2V3 and so on, where rightmost vowel is the trigger and the vowels leftward are targets), the presence or absence of intervening /\textscripta/, and harmony status (harmonized vs non-harmonized) (see Table~\ref{tab:sample_nonword_inventory}). The same templates are used across the three languages with language-specific orthography, and related variants are kept within the same cross-validation fold.

\subsection{TTS Systems}

We synthesize 5 realizations of each nonword type per TTS system, resulting in 960 tokens per language per system and 1920 tokens per language across the studied systems. We use male voices from two TTS systems: (a) \textit{Indic Parler-TTS} \cite{indicparler_sankar25_interspeech} and (b) \textit{Meta's Massively Multilingual Speech (MMS) TTS} \cite{mms300m_pratap2024scaling}. 

Indic Parler-TTS is a multilingual Indic text-to-speech system based on the Parler-TTS framework \cite{lacombe-etal-2024-parler-tts}. 
Its training data includes 69.8 hours of Assamese, 140 hours of Bengali, and 802.8 hours of English speech. The system reports native-speaker evaluation scores of $87.4 \pm 1.8$ for Assamese and $86.2 \pm 1.9$ for Bengali. MMS-TTS uses the VITS architecture and provides separate language-specific checkpoints. It covers 1,107 languages, including Assamese, Bengali, and English. 

We accessed both TTS systems through Hugging Face \footnote{Indic Parler-TTS: \url{https://huggingface.co/ai4bharat/indic-parler-tts}; MMS-TTS: \texttt{facebook/mms-tts-asm} (Assamese), \texttt{facebook/mms-tts-ben} (Bengali), and \texttt{facebook/mms-tts-eng} (English).}. Vowel boundaries in generated speech were annotated with the Montreal Forced Aligner \cite{mcauliffe2017mfa}, using AI4Bharat's IndicMFA acoustic models and G2P dictionaries \cite{ai4bharat2024indicmfa} for Assamese and Bengali and the \texttt{eng-us-arpa} model for English. Next, the force-aligned textgrids were manually checked against the synthetic audio. Tokens were excluded when audio or alignment output was unavailable or when the audio was unintelligible. Segment boundaries were corrected manually by the first author, and IPA labels of each vowel and consonant were included in the textgrids. 

\subsection{Embedding Extraction from Pretrained Models}

Each waveform is passed through each frozen S3M, and the hidden states are extracted from all 24 transformer layers. The convolutional encoder downsamples the 16 kHz input by a factor of 320, producing representations at 50 Hz. Vowel-level representations are computed by mean-pooling hidden states over TextGrid-aligned vowel intervals. Word-level representations are obtained by mean-pooling over the full word interval. Each vowel or word token is thus represented by one 1024-dimensional vector per layer.

\subsection{Experiment 1: Layerwise Probing on Human Speech}\label{sec:exp1}

We train separate logistic regression classifiers at each transformer layer for two tasks: vowel-level ATR classification and word-level harmony-status classification. In \textbf{vowel-level ATR classification}, the probe predicts whether a vowel is [+ATR] or [-ATR] from its mean-pooled vowel representation. In \textbf{word-level harmony-status classification}, the probe predicts whether a word is harmonized or non-harmonized from its mean-pooled word representation. We use five-fold \texttt{GroupKFold} cross-validation grouped by lexeme. This prevents tokens from the same lexical item from appearing in both training and test folds. We report accuracy, macro-F1, and ROC-AUC for each task and model at its best layer. Peak layers are selected separately for the two tasks on the same lexeme-grouped folds. Experiments~2 and~3 use each model's peak vowel-level ATR layer, and we report all-layer results for the main Experiment~2 diagnostics to show that the conclusions do not depend on this choice.

\subsection{Baselines}\label{sec:baselines}

We compare probe performance against the majority, stratified-random, F1-only, and 39-D MFCC baselines. The majority baseline predicts the most frequent class. The stratified-random baseline samples predictions from the empirical label distribution over 1,000 iterations. The F1-only baseline uses midpoint F1 for vowel-level ATR classification and mean midpoint F1 across the vowels in each word for word-level harmony-status classification. The MFCC baseline \citep{iskarous2025mfcc} uses 13 coefficients (including c0) with their first- and second-order deltas, computed over the word (25 ms Hann window, 10 ms hop, 40 mel bands) and averaged over frames whose centers fall within the vowel interval. The acoustic baselines use the same lexeme-grouped cross-validation as the S3M probes. As a speaker-control analysis, we additionally evaluate the MFCC baseline with training-fold-only speaker normalization.

For vowel-level ATR classification, we also train probes on labels shuffled across tokens within each lexeme. Results are averaged over five permutations per layer. This control is not applied to word-level harmony status because that label is constant within each lexeme. To directly examine the surface vowel composition account, we reconstruct word-level harmony status from out-of-fold vowel ATR predictions. We combine the out-of-fold vowel-level prediction probabilities at each model's peak ATR layer into probabilistic word-level composition predictions, and apply the same procedure to the MFCC vowel predictions. We compare the S3M compositions with the corresponding direct word-level probes using paired lexeme-bootstrap CIs.

\subsection{Experiment 2: Masking and Process Diagnostics}\label{sec:exp2}

Experiment 2 uses each model's peak vowel-level ATR-classification layer from Experiment 1 to test whether the recoverable ATR information exhibits patterns consistent with Assamese harmony. We evaluate contextual ATR recoverability, directionality, and distance sensitivity. In all three diagnostics, the target vowel's waveform interval is replaced before encoding with Gaussian noise scaled to the median RMS of the other annotated vowels in the word, so the encoder never receives the target vowel interval. The target's ATR category is then predicted from the mean representation of the relevant context vowels (Appendix~\S\ref{sec:app_masking}).

For \textbf{cross-vowel masking}, the probe predicts the ATR value of the held-out vowel from the mean representation of all other vowels in the word. Accuracy above baseline indicates that the surrounding context carries ATR-relevant information but does not distinguish between co-occurrence encoding and rule learning. For \textbf{directionality}, eligible targets are word-internal vowels with at least one vowel on each side (N = 2,310 from 38 lexemes). Each target is predicted separately from the vowels to its right and from the vowels to its left, using separate probes on the same targets and folds. Directional bias is right-context minus left-context accuracy, so positive values indicate the right-context advantage expected of regressive harmony. For \textbf{distance sensitivity}, accuracy is compared across target-to-rightmost-[+ATR]-vowel distance bins (1, 2, 3+), using the vowels to the right of the target as context. This tests whether contextual ATR prediction varies with the distance between the context vowel and the target.

As an additional control, we train a target-free symbolic logistic regression classifier using only non-target vowel identity and ATR information together with positional and contextual features. The classifier receives no waveform, MFCC, S3M representation, target-vowel identity, or target ATR information, and is evaluated using the same lexeme-grouped cross-validation.

\subsection{Experiment 3: Synthetic Speech Probing and Cross-Domain Transfer}\label{sec:exp3}

Experiment 3 separates information that is recoverable within synthetic speech from information that remains stable across human and synthetic domains. We evaluate two settings at each model's peak human-speech ATR classification layer from Experiment 1. In \textbf{within-TTS probing}, probes are trained and tested within the same language and TTS-system condition using five-fold GroupKFold grouped by nonword family. In \textbf{human-to-TTS transfer}, probes trained on human Assamese representations are evaluated directly on TTS-generated nonwords without retraining. As an acoustic transfer control, we apply the 39-D MFCC baseline across the same human-to-TTS boundary.\footnote{The scaler and logistic-regression classifier are fit on human Assamese vowels and applied directly to the TTS vowels without refitting.} Additionally, we test sensitivity to the Assamese /\textscripta/ blocker configuration using matched synthetic pairs in which an intervening /e,o/ is replaced by /\textscripta/ while target, trigger, distance, frame, TTS system and seed are held fixed. The blocker effect is measured as the change from blocked to unblocked in target correct-class probability.

We run vowel-level ATR probing on Assamese, Bengali, and English nonwords generated by Indic Parler-TTS and MMS-TTS, reporting the two systems separately. Assamese is the primary test condition. Bengali is a neighboring Indo-Aryan language and exhibits local, non-iterative ATR harmony, providing a structural contrast with Assamese long-distance harmony \cite{dey1979rule,lahiri_2000,mahanta_directionality_2007}. English serves as a non-harmony comparison condition. Successful classification of English nonwords, therefore, cannot be interpreted as evidence of ATR harmony knowledge and may instead reflect acoustic separability, stimulus structure, or TTS-domain regularities.

\section{Findings}

\subsection{Experiment 1: Human Speech Probing}

\begin{figure}[!t]
    \centering
    \includegraphics[width=\columnwidth]{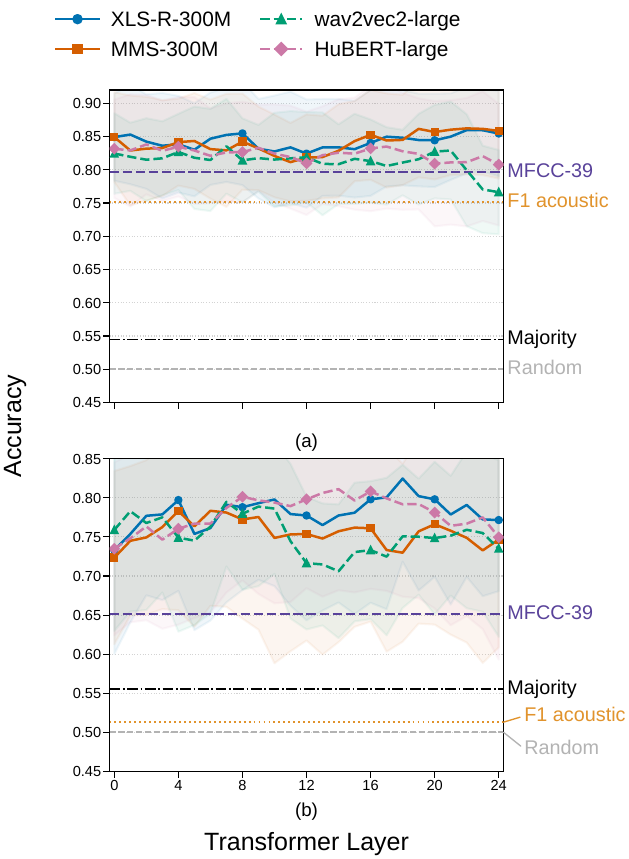}
    \caption{Layerwise (a) ATR and (b) harmony probing accuracy across four S3Ms, with $\pm$1 SD bands and baselines.}
    \label{fig:probing-results}
\end{figure}

\paragraph{Vowel-level ATR classification.} The ATR category is strongly recoverable from all four models (see probing results and acoustic baselines in Table \ref{tab:human_probe_baselines} and Figure \ref{fig:probing-results}). \textbf{MMS-300m} peaks at 86.3\% accuracy at \textit{layer 22}, \textbf{XLS-R-300m} at 86\% at \textit{layer 22}, \textbf{HuBERT} at 83.9\% at \textit{layer 2}, and \textbf{w2v2} at 83.6\% at \textit{layer 7}. The English-only models peak in early layers, where prior work locates mostly acoustic-phonetic information (\S\ref{sec:background}), whereas both multilingual models peak in the final layers. The MFCC baseline reaches 79.7\% compared to 75.2\% for the F1-only acoustic baseline. The S3Ms exceed the stronger acoustic baseline by 3.9--6.6 percentage points, though the difference alone does not signal process-level encoding. The multilingual models show a small numerical advantage over the English-only models (86.2\% vs 83.8\% mean accuracy). Across models and layers, true-label probes exceed the accuracy of shuffled-label probes, confirming that performance depends on the ATR labels rather than arbitrary assignments. However, this control does not distinguish acoustic recoverability from process-level encoding.

\paragraph{Word-level harmony classification.} Word-level harmony status is also recoverable across all models: \textbf{XLS-R-300m} reaches 82.5\% (\textit{Layer 18}), \textbf{w2v2} 79.5\% (\textit{Layer 7}), \textbf{HuBERT} 81.1\% (\textit{Layer 14}), and \textbf{MMS-300m} 78.3\% (\textit{Layer 6}). 
The mean-F1 baseline reaches 51.3\% and MFCC composition from vowel-level predictions reaches 65.1\%. Performance is nearly identical for the multilingual and English-only models (80.4\% vs. 80.3\% mean accuracy), suggesting that this level of recoverability is not specific to multilingual or harmony-bearing language exposure. Reconstructing harmony status from out-of-fold vowel category predictions further supports the surface composition account. S3M composition reaches 79.6--84.7\% accuracy compared to 78.3--82.5\% for direct word probes, with all paired direct-minus-composition 95\% CIs including zero. Therefore, we can argue that word-level harmony type can be recovered from the constituent vowel predictions without a reliable advantage for a separate direct word-level probe.

\begin{table}[t]
\centering
\resizebox{\columnwidth}{!}{%
\begin{tabular}{llcrrr}
\toprule
\textbf{Task} & \textbf{Model / Baseline} & \textbf{Layer} &
\textbf{Acc.\ (\%)} & \textbf{Macro-F1 (\%)} & \textbf{AUC (\%)} \\
\midrule
ATR classification & Majority baseline & -- & 54.5 & 35.3 & -- \\
ATR classification & Stratified random & -- & 50.2 & 49.7 & -- \\
ATR classification & F1-only acoustic  & -- & 75.2 $\pm$ 6.4 & 74.4 & 80.6 \\
ATR classification & MFCC           & -- & \textbf{79.7 $\pm$ 7.0} & 79.4 & 87.4 \\
\cmidrule(lr){2-6}
ATR classification & XLS-R-300m     & 22 & 86 $\pm$ 6.5 & 85.8 & 93.3 \\
ATR classification & MMS-300m       & 22 & \textbf{86.3 $\pm$ 6.9} & 86.1 & 92.9 \\
ATR classification & wav2vec2-large &  7 & 83.6 $\pm$ 7.1 & 83.3 & 89.3 \\
ATR classification & HuBERT-large   &  2 & 83.9 $\pm$ 7.5 & 83.6 & 90.4 \\
\midrule
Word harmony & Majority baseline & -- & 55.5 & -- & -- \\
Word harmony & Stratified random & -- & 50.6 $\pm$ 1.0 & -- & -- \\
Word harmony & F1-only acoustic & -- & 51.3 & 48.3 & 62.6 \\
Word harmony & MFCC & -- & \textbf{65.1} & 64.4 & 78.6 \\
\cmidrule(lr){2-6}
Word harmony & XLS-R-300m     & 18 & \textbf{82.5 $\pm$ 10.6} & 82.3 & 87.2 \\
Word harmony & MMS-300m       &  6 & 78.3 $\pm$ 12.2 & 78.1 & 85.2 \\
Word harmony & wav2vec2-large &  7 & 79.5 $\pm$ 8.3  & 79.3 & 87.3 \\
Word harmony & HuBERT-large   & 14 & 81.1 $\pm$ 12.9 & 80.9 & 86.1 \\
\bottomrule
\end{tabular}%
}
\caption{Peak-layer results for vowel ATR classification and word-level harmony-status classification, with task-specific baselines. Accuracy is reported as mean $\pm$ standard deviation.}
\label{tab:human_probe_baselines}
\end{table}

Experiment 1 thus supports the acoustic recoverability and surface vowel composition accounts (\S\ref{sec:framework}), but does not provide evidence for phonological process encoding. Experiment 2 tests whether the recovered information exhibits the process-specific patterns expected of Assamese harmony.

\subsection{Experiment 2: Masking and Process Diagnostics}

\paragraph{Cross-vowel masking.} When the target vowel is masked before encoding, ATR accuracy ranges from 65.1\% (w2v2) to 71.2\% (XLS-R-300m), above the 54.5\% majority baseline (Table \ref{tab:exp2_diagnostics}). Compared with post-encoding exclusion, pre-encoding masking results in a 3.2 to 10.6 percentage-point reduction in accuracy (Table \ref{tab:appendix_exp2_ci}); the paired CI includes zero only for XLS-R-300m. Therefore, ATR-relevant information remains recoverable from the surrounding vowels even when the encoder cannot access the target acoustics. Moreover, the target-free symbolic control, reaching 78.6\% accuracy (95\% CI: 70.7--86), shows that substantial target ATR predictability is also available from the non-target surface vowel sequence. 

\paragraph{Directionality.} For each eligible target vowel, we compare the prediction from its right-side and left-side contexts. Directional bias, calculated as right-context minus left-context accuracy, is negative for all models: -6.2 percentage points for XLS-R-300m, -3.2 for MMS-300m, -9 for wav2vec2-large, and -1.9 for HuBERT-large. All paired 95\% CIs include zero, so these differences are treated as descriptive rather than evidence for a reliable directional asymmetry. 

\paragraph{Distance sensitivity.} We do not observe a consistently monotonic decline in prediction accuracy with distance. Accuracy at distance 1 is 81\%, 81.5\%, 79.2\%, and 79.8\% for XLS-R-300m, MMS-300m, wav2vec2-large, and HuBERT-large, respectively, and decreases at distance 2 to 76.1\%, 77.9\%, 67.8\%, and 76.4\%. At distance 3+, accuracy is 73.2\%, 83.6\%, 73.9\%, and 76.3\%, but this condition contains only 287 observations from four lexemes and has very wide confidence intervals. 

\begin{figure}[!ht]
    \centering
    \includegraphics[width=\columnwidth]{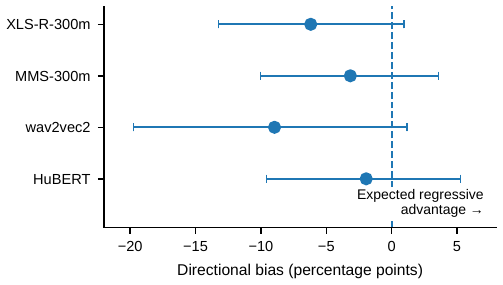}
    \caption{Directionality diagnostic under pre-encoding masking. No model shows a regressive (right-context) advantage, and all paired 95\% CIs include zero.}
    \label{fig:exp2_process}
\end{figure}

\begin{table}[!ht]
\centering
\resizebox{\columnwidth}{!}{
\begin{tabular}{lrrrr}
\toprule
\textbf{Diagnostic} & \textbf{XLS-R} & \textbf{MMS} &
\textbf{w2v2} & \textbf{HuBERT} \\
\midrule
Pre-encoding masking (\%) & 71.2 & 70.3 & 65.1 & 67 \\
\quad Majority baseline (\%) & 54.5 & 54.5 & 54.5 & 54.5 \\
\quad Symbolic control (\%) & 78.6 & 78.6 & 78.6 & 78.6 \\
Directional bias$^{\dagger}$ (pp) & -6.2 & -3.2 & -9.0 & -1.9 \\
Distance 1 (\%) [maj.\ 76.8] & 81 & 81.5 & 79.2 & 79.8 \\
Distance 2 (\%) [maj.\ 70.5] & 76.1 & 77.9 & 67.8 & 76.4 \\
Distance 3+ (\%) [maj.\ 82.2] & 73.2 & 83.6 & 73.9 & 76.3 \\
\bottomrule
\end{tabular}}
\caption{Experiment~2 diagnostics at each model's peak ATR layer. $^{\dagger}$Directional bias is right-context minus left-context accuracy. Full confidence intervals and sample sizes are reported in Appendix~\S\ref{sec:appendix_exp2}.}
\label{tab:exp2_diagnostics}
\end{table}

The results from these process-level diagnostics limit the interpretation of Experiment 1. Cross-vowel masking is compatible with the surface vowel composition account, and the target-free symbolic control further shows that target ATR is predictable from non-target surface-sequence information. However, the directional differences are unreliable, as all confidence intervals include zero. The distance results are compatible with locality-sensitive contextual prediction at shorter distances, but the sparse distance-3+ condition does not support a monotonic decline. The diagnostics, therefore, do not provide positive evidence that the representations encode the productive process of Assamese harmony.

\subsection{Experiment 3: Synthetic-Speech Probing and Cross-Domain Transfer}

\paragraph{Within-TTS probing.} Table~\ref{tab:tts_transfer} reports within-TTS and human-to-TTS vowel-level ATR accuracy at the peak human-speech ATR layers. At these layers, ATR classification remains high within both TTS systems. For Indic Parler-TTS, accuracy ranges from 95--96.4\% in Assamese, 95.8--96.6\% in Bengali, and 93.2--94.6\% in English. For MMS-TTS, the corresponding ranges are 93.6--96.7\%, 94.9--96.8\%, and 87.4--89.8\%. The strong English results show that ATR categories are recoverable from synthetic vowel realizations even without a vowel-harmony system. In contrast, the lower MMS-TTS English results show that their separability also depends on the synthesis system.

\begin{figure}[!ht]
    \centering
    \includegraphics[width=\columnwidth]{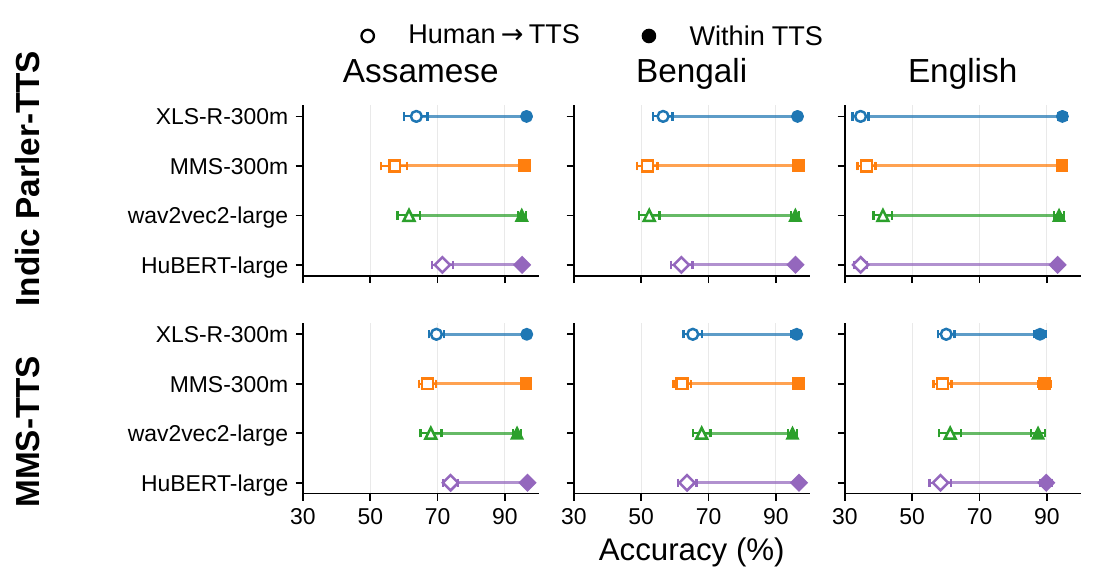}
    \caption{Vowel-level ATR accuracy for within-TTS probing and human-to-TTS transfer at the human-selected ATR layers.}    
    \label{fig:exp3_transfer}
\end{figure}

\paragraph{Human-to-TTS transfer.}Transfer from human Assamese is much weaker and more variable. For Indic Parler-TTS, accuracy ranges from 57.3--71.4\% in Assamese, 51.9--61.9\% in Bengali, and 34.7--41.3\% in English. For MMS-TTS, the corresponding ranges are 67--73.9\%, 62.2--68\%, and 58.4--61.3\%. Across model and language combinations, within-TTS accuracy exceeds human-to-TTS transfer by 23.7--59.9 percentage points for Indic Parler-TTS and 22.8--34.5 percentage points for MMS-TTS. Indic Parler-TTS English transfer falls below chance, with AUCs of 23.6--40.4 (Table~\ref{tab:exp3_vowel_full}).

The human-trained MFCC control also shows limited cross-domain transfer, with accuracy ranging from 49.4\% to 69.5\% (Table~\ref{tab:exp3_mfcc_transfer}). In the MMS-TTS conditions, balanced accuracy remains near chance (51.1--52.1\%) despite raw accuracies of 55--59\%. The comparison cuts both ways. For MMS-TTS Assamese, S3M transfer is clearly better than MFCC transfer (balanced accuracy 62.9--70.9\% vs 52.1\%), whereas for Indic Parler-TTS Assamese the MFCC control matches or exceeds the S3Ms (70.6\% vs 60.1--70\%). Thus, the human-to-TTS degradation is not specific to the S3M representations and can plausibly reflect human-synthetic domain shift. Therefore, we cannot interpret weak S3M transfer as evidence against phonological process encoding. The results instead show that ATR information can be highly recoverable within synthetic speech while remaining substantially less stable across human and synthetic domains.

\begin{table}[!ht]
\centering
\resizebox{\columnwidth}{!}{
\begin{tabular}{lllrrrr}
\toprule
\textbf{TTS system} & \textbf{Evaluation} & \textbf{Language} &
\textbf{XLS-R} & \textbf{MMS} & \textbf{w2v2} & \textbf{HuBERT} \\
\midrule
\multirow{6}{*}{Indic Parler-TTS}
& $\bullet$ Within TTS & Assamese & 96.4 & 95.9 & 95 & 95.1 \\
& $\circ$ Human$\rightarrow$TTS & Assamese & 63.7 & 57.3 & 61.5 & 71.4 \\
& $\bullet$ Within TTS & Bengali & 96.4 & 96.6 & 95.8 & 95.8 \\
& $\circ$ Human$\rightarrow$TTS & Bengali & 56.5 & 51.9 & 52.4 & 61.9 \\
& $\bullet$ Within TTS & English & 94.6 & 94.5 & 93.6 & 93.2 \\
& $\circ$ Human$\rightarrow$TTS & English & 34.7 & 36.4 & 41.3 & 34.7 \\
\midrule
\multirow{6}{*}{MMS-TTS}
& $\bullet$ Within TTS & Assamese &  96.5 & 96.2 & 93.6 & 96.7 \\
& $\circ$ Human$\rightarrow$TTS & Assamese & 69.7 & 67 & 68 & 73.9 \\
& $\bullet$  Within TTS & Bengali & 96.2 & 96.7 & 94.9 & 96.8 \\
& $\circ$ Human$\rightarrow$TTS & Bengali & 65.3 & 62.2 & 68 & 63.6 \\
& $\bullet$  Within TTS & English & 88 & 89.3 & 87.4 & 89.8 \\
& $\circ$ Human$\rightarrow$TTS & English & 60.1 & 59 & 61.3 & 58.4 \\
\bottomrule
\end{tabular}}
\caption{Vowel-level ATR accuracy (\%) for within-TTS probing and human-to-TTS transfer.}
\label{tab:tts_transfer}
\end{table}

\paragraph{Blocker sensitivity.} Across Assamese and Bengali, replacing intervening /e,o/ with /\textscripta/ lowers target correct-class probability (P([+ATR])) in all 16 model--TTS conditions, with all paired 95\% CIs excluding zero (Table~\ref{tab:exp3_blocker}). English effects are inconsistent. Thus, the representations appear sensitive to the blocker configuration in these synthetic forms, but it remains questionable whether an abstract blocking rule has been learned by these representations.

\begin{table}[!t]
\centering
\resizebox{\columnwidth}{!}{%
\begin{tabular}{llrrrr}
\toprule
\textbf{Lang.} & \textbf{TTS} & \textbf{XLS-R (L22)} & \textbf{MMS (L22)} & \textbf{w2v2 (L7)} & \textbf{HuBERT (L2)} \\
\midrule
\multirow{2}{*}{Asm.} & Parler & -27.4 [-34.7, -20.3] & -16.2 [-21.6, -11.0] & -26.1 [-33.0, -19.4] & -29.4 [-38.1, -21.0] \\
 & MMS & -25.0 [-34.0, -16.0] & -19.8 [-27.1, -13.0] & -20.6 [-28.1, -13.4] & -28.1 [-35.7, -20.9] \\
\midrule
\multirow{2}{*}{Ben.} & Parler & -30.4 [-38.5, -22.5] & -23.1 [-29.7, -16.8] & -20.7 [-28.6, -12.9] & -9.9 [-15.9, -4.4] \\
 & MMS & -30.8 [-39.3, -22.6] & -24.5 [-31.5, -17.9] & -22.0 [-31.1, -13.4] & -12.5 [-20.0, -5.8] \\
\midrule
\multirow{2}{*}{Eng.} & Parler & -9.7 [-19.4, -0.2] & -5.2 [-15.0, 4.5] & -5.1 [-12.6, 2.6] & +10.3 [0.7, 19.8] \\
 & MMS & -5.2 [-12.6, 2.3] & -5.0 [-12.9, 3.5] & -7.1 [-16.7, 2.2] & -8.5 [-18.3, 1.4] \\
\bottomrule
\end{tabular}}
\caption{Matched /\textscripta/ blocker diagnostic. Values are blocked minus unblocked target P([+ATR]) in percentage points, with paired 95\% CIs.} 
\label{tab:exp3_blocker}
\end{table}

\section{Conclusion}

In this paper, we presented a diagnostic framework for distinguishing phonological recoverability from process-level encoding in self-supervised speech models, using Assamese vowel harmony as a test case. Across all four models, vowel ATR category and the word-level harmony status were linearly recoverable, but these results remained compatible with acoustic cues and surface vowel composition. Pre-encoding masked-context probes showed that ATR-related information remains recoverable from surrounding vowels, while the target-free symbolic control showed that substantial predictability is also available from the surface vowel sequence. The directionality results were inconclusive, and the distance results did not support a consistent monotonic decline. When domain transfer was examined using probes trained on human Assamese, ATR classification remained high within both TTS systems across Assamese, Bengali and English, while human-to-TTS transfer was much weaker. The MFCC transfer control showed that this degradation can also arise from the shift from human to synthetic domain. Matched synthetic /\textscripta/ substitutions showed sensitivity to the blocker configuration in Assamese and Bengali without establishing representation of an abstract blocking rule.


The overall findings do not provide positive evidence that the models encode Assamese harmony as a productive phonological process. They show that high probing accuracy can arise without the structural patterns expected of the process under study. Phonological labels may be recoverable from acoustic information, surface composition, or contextual regularities without demonstrating the structural behavior of the process itself. Claims about phonological knowledge in S3Ms should therefore be supported by strong acoustic baselines, controls for surface predictability, process-specific diagnostics, and generalization tests that separate linguistic structure from domain effects. All in all, we argue that probing methodology should test not only recoverability but also whether representations encode the dependencies that define the phonological process. 

\section*{Limitations}

The study is limited to one Assamese variety, one human-speech corpus, four S3Ms, and two TTS systems. We also could not test trigger specificity because our corpora do not contain matched contexts that contrast the [+high, +ATR] triggers /i, u/ with non-triggering [+ATR] /e, o/ in the same position, so it remains untested whether the representations are sensitive to Assamese trigger conditions. The findings may therefore differ across speakers, dialects, model families, or synthesis systems. In addition, the synthetic analyses may be affected by TTS-specific regularities, imperfect nonword realization, and forced-alignment error; token retention was also lower for Indic Parler-TTS than for MMS-TTS. 

\section*{Generative AI Use Disclosure}
Generative AI tools were used for code auto-completion and language editing, including restructuring and clarity improvements. All generated suggestions and code were reviewed and verified by the authors. All conceptual, methodological, and scientific decisions were made by the authors.

\section*{Ethical Considerations}

The present study conducts secondary computational analysis of an existing speech corpus introduced in \citet{fiwgan_interspeech_2024}. No new participants were recruited and no new human-participant data were collected for this study. No raw speech recordings or participant identifiers are included in the submitted artifacts.



\bibliography{eacl_bib}
\appendix
\section{Model Details}
\label{sec:app_models}

Table~\ref{tab:model_inventory} summarizes the four S3Ms used in the study. wav2vec2 and HuBERT provide a comparison of models pretrained on English Libri-Light speech using different self-supervised objectives. This comparison is descriptive and does not isolate the effect of the pretraining objective.

\begin{table}[!ht]
\centering
\resizebox{\columnwidth}{!}{
\begin{tabular}{lllr}
\toprule
\textbf{Model} & \textbf{Scope} & \textbf{Objective} & \textbf{Dim.} \\
\midrule
XLS-R-300m & Multilingual & Contrastive & 1024 \\
MMS-300m & Multilingual & Contrastive & 1024 \\
wav2vec2-large & English-only & Contrastive & 1024 \\
HuBERT-large & English-only & Masked prediction & 1024 \\
\bottomrule
\end{tabular}}
\caption{S3Ms used in the study. All models have 24 transformer layers and are used as frozen feature extractors.}
\label{tab:model_inventory}
\end{table}
\section{Embedding Extraction: Formal Definition}
\label{sec:app_extraction}

The convolutional encoder downsamples 16\,kHz input by a factor of 320, yielding a frame rate of 50\,Hz. For a vowel interval $v = [s_v, e_v]$, the vowel-level representation at layer $\ell$ is:
\begin{equation}
z^{(\ell)}_v = \frac{1}{|I_v|}\sum_{t \in I_v} h^{(\ell)}_t
\label{eq:appendix_vowel_pooling}
\end{equation}
where $I_v$ is the set of SSL frames falling within the vowel boundary and $h^{(\ell)}_t$ is the hidden state at frame $t$ in layer $\ell$. For word-level probing, the same mean-pooling is applied over all frames corresponding to the word token. All probes were implemented as a \texttt{StandardScaler}--\texttt{LogisticRegression} pipeline with $C=1.0$, the \texttt{lbfgs} solver, \texttt{max\_iter}=1000, and random seed 42. No hyperparameter search was conducted.

\section{Masking Diagnostics: Formal Definition}
\label{sec:app_masking}
The masking diagnostics test whether ATR information about a held-out vowel is recoverable from the representations of other vowels in the same word. For each target vowel $v_i$, we construct a masked waveform $\tilde{x}^{(i)}$ in which the target interval is replaced with Gaussian noise scaled to the median RMS of the other annotated vowels in the word. The masked waveform is then encoded, so the encoder never receives the target vowel interval. Let $\tilde{z}^{(\ell)}_{v_j}$ denote the pooled representation of context vowel $v_j$ (Eq.~\ref{eq:appendix_vowel_pooling}) computed from $\tilde{x}^{(i)}$. For a word containing vowels $V_w = \{v_1,\ldots,v_m\}$ and a context set $C_i \subseteq V_w \setminus \{v_i\}$, the context representation at layer $\ell$ is:

\begin{equation}
c^{(\ell)}_{v_i} = \frac{1}{|C_i|} \sum_{v_j \in C_i} \tilde{z}^{(\ell)}_{v_j}.
\end{equation}

$C_i$ contains all other vowels for cross-vowel masking, the vowels to the left or to the right of $v_i$ for directionality, and the vowels to the right of $v_i$ for distance sensitivity. The probe then predicts the ATR value of the held-out vowel:

\begin{equation}
\hat{y}_{v_i} = f_{\theta}(c^{(\ell)}_{v_i}).
\end{equation}

In the post-encoding comparison, $\tilde{z}$ is replaced by representations computed from the original, unmasked waveform.

\section{Data and Stimulus Details}
\label{sec:appendix_data}
\subsection{Synthetic Nonword Design}
\label{sec:appendix_nonwords}

Each cell of the design (vowel class $\times$ distance $\times$ blocker $\times$ harmony) contains 8 nonword types. The same 192 nonword types are used across all three languages (Assamese, Bengali, English), with orthographic forms adapted to each language's writing conventions for TTS input (Table \ref{tab:sample_nonword_inventory}). For each TTS system, 5 realizations per nonword type are generated, yielding 960 tokens per language per system and 1,920 tokens per language across both systems.

\begin{table}[!ht]
\centering
\resizebox{\columnwidth}{!}{
\begin{tabular}{lllllll}
\toprule
\textbf{Nonce form} & \textbf{IPA} & \textbf{Vowels} & \textbf{Trigger} &
\textbf{Condition} & \textbf{Assamese input} & \textbf{Bengali input} \\
\midrule
peti     & pe.ti       & e.i     & i & front, harmonized, distance 1 & \bn{পেতি}     & \bn{পেতি} \\
p\textscripta ti     & p\textscripta.ti       & \textscripta.i     & i & front, blocked/non-harmonized & \bn{পাতি}     & \bn{পাতি} \\
potu     & po.tu       & o.u     & u & back, harmonized, distance 1  & \bn{পোতু}     & \bn{পোতু} \\
p\textopeno t\textscripta pu   & p\textopeno.t\textscripta.pu    & \textopeno.\textscripta.u   & u & back, blocker present         & \bn{পোতাপু}   & \bn{পোতাপু} \\
\bottomrule
\end{tabular}}
\caption{Representative sample of the synthetic nonword inventory used for TTS evaluation.}
\label{tab:sample_nonword_inventory}
\end{table}

\section{Additional Experiment 1 Results}
\label{sec:appendix_exp1}

\subsection{Permutation Control}
\label{sec:appendix_permutation}

For vowel-level ATR classification, labels are shuffled across tokens within each lexeme. Probes are trained on five shuffled-label assignments at every layer. The resulting control measures whether performance depends on the true ATR labels rather than arbitrary within-lexeme assignments. A large control gap may nevertheless arise from acoustic recoverability and therefore does not establish process-level encoding. Table~\ref{tab:selectivity} reports the layer at which each model shows its largest difference between true-label and shuffled-label accuracy. These layers are selected by the maximum control gap and therefore need not correspond to the peak ATR-classification layers reported in the main text.

\begin{table}[h]
\centering
\small
\begin{tabular}{lrrr}
\toprule
\textbf{Model} &
\textbf{Layer} &
\textbf{True-label acc.} &
\textbf{Control gap} \\
\midrule
XLS-R-300m     & 17 & 84.8\% & 22 pp \\
MMS-300m       & 17 & 84.4\% & 22 pp \\
wav2vec2-large &  9 & 80.8\% & 19 pp \\
HuBERT-large   &  3 & 81.7\% & 19 pp \\
\bottomrule
\end{tabular}
\caption{Permutation-control results at the layer with the largest
true-label versus shuffled-label accuracy difference for each model.
These layers are selected by maximum control gap and need not coincide
with the peak ATR-classification layers.}
\label{tab:selectivity}
\end{table}

\section{Additional Experiment 2 Results}
\label{sec:appendix_exp2}

\subsection{Confidence Intervals and Baselines}
\label{sec:appendix_exp2_baselines}

Table~\ref{tab:appendix_exp2_ci} reports confidence intervals, sample sizes, and balanced accuracies for the Experiment~2 diagnostics at each model's peak ATR layer. All intervals are 95\% lexeme-clustered bootstrap CIs. The masking majority baseline is 54.5\% [43.3, 65.3] and the stratified-random baseline 50.2\% [48.4, 51.9]. For the directionality targets, the subset majority baseline is 62.7\%.

\begin{table}[!ht]
\centering
\resizebox{\columnwidth}{!}{%
\begin{tabular}{llrrrr}
\toprule
\textbf{Diagnostic} & \textbf{Measure} & \textbf{XLS-R (L22)} & \textbf{MMS (L22)} & \textbf{w2v2 (L7)} & \textbf{HuBERT (L2)} \\
\midrule
\multirow{3}{*}{\shortstack[l]{Masking}}
& Pre-encoding & 71.2 [63.3, 78.2] & 70.3 [62.5, 77.6] & 65.1 [57.8, 72.0] & 67.0 [59.1, 74.3] \\
& Post-encoding & 74.3 [66.6, 81.4] & 78.2 [70.6, 85.2] & 72.3 [65.1, 79.0] & 77.6 [70.2, 84.1] \\
& Pre $-$ post (pp) & $-$3.2 [$-$7.0, 0.3] & $-$7.9 [$-$11.9, $-$4.4] & $-$7.1 [$-$10.6, $-$4.0] & $-$10.6 [$-$14.6, $-$6.9] \\
\midrule
\multirow{3}{*}{\shortstack[l]{Directionality\\($N$ = 2,310; 38 lex.)}}
& Left context & 80.0 & 79.7 & 78.0 & 75.3 \\
& Right context & 73.9 & 76.6 & 69.0 & 73.3 \\
& Right $-$ left (pp) & $-$6.2 [$-$13.2, 0.9] & $-$3.2 [$-$10.0, 3.6] & $-$9.0 [$-$19.7, 1.2] & $-$1.9 [$-$9.6, 5.3] \\
\midrule
Distance 1 (maj.\ 76.8) & Acc.\ [CI]; BAcc. & 81.0 [72.0, 89.1]; 69.7 & 81.5 [71.4, 90.2]; 71.2 & 79.2 [69.4, 88.1]; 68.2 & 79.8 [70.5, 88.1]; 71.2 \\
Distance 2 (maj.\ 70.5) & Acc.\ [CI]; BAcc. & 76.1 [64.7, 86.7]; 69.2 & 77.9 [66.1, 87.7]; 73.4 & 67.8 [54.0, 80.6]; 57.3 & 76.4 [64.9, 86.8]; 71.2 \\
Distance 3+ (maj.\ 82.2) & Acc.\ [CI]; BAcc. & 73.2 [21.4, 100]; 48.3 & 83.6 [54.0, 97.9]; 79.3 & 73.9 [28.6, 97.4]; 54.1 & 76.3 [30.6, 100]; 54.9 \\
\bottomrule
\end{tabular}}
\caption{Experiment~2 diagnostics with lexeme-clustered 95\% CIs. Accuracies are percentages; differences are percentage points. BAcc.\ is balanced accuracy. Distance bins 1, 2, and 3+ contain 1,461, 1,102, and 287 targets from 32, 24, and 4 lexemes, with [-ATR]/[+ATR] counts of 339/1,122, 325/777, and 51/236. Positive directional values would indicate the right-context advantage expected of regressive harmony.}
\label{tab:appendix_exp2_ci}
\end{table}

\subsection{All-Layer Sensitivity}\label{sec:appendix_exp2_layers}

Table~\ref{tab:appendix_exp2_layers} summarizes pre-encoding masking accuracy and directional bias across all layers. Directional bias is negative at every layer for every model.

\begin{table}[!ht]
\centering
\resizebox{\columnwidth}{!}{%
\begin{tabular}{lrrr}
\toprule
\textbf{Model} & \textbf{Masking range (\%)} & \textbf{Best layer} & \textbf{Right $-$ left range (pp)} \\
\midrule
XLS-R-300m & 63.3--73.0 & 24 & $-$10.3 to $-$0.3 \\
MMS-300m & 64.2--72.3 & 16 & $-$10.0 to $-$2.3 \\
wav2vec2-large & 63.0--68.5 & 24 & $-$11.9 to $-$0.8 \\
HuBERT-large & 64.2--70.4 & 14 & $-$10.0 to $-$1.9 \\
\bottomrule
\end{tabular}}
\caption{Pre-encoding masking accuracy and directional bias across all layers.}
\label{tab:appendix_exp2_layers}
\end{table}

\section{Additional Experiment 3 Results}
\label{sec:appendix_exp3}

Tables~\ref{tab:exp3_mfcc_transfer}--\ref{tab:exp3_word_full} provide the complete Experiment~3 metrics and supplementary word-level results. All evaluations use the human-speech layers selected in Experiment~1. Bracketed values are family-bootstrap 95\% confidence intervals for accuracy.

\subsection{Human-to-TTS MFCC Transfer}

\begin{table}[!ht]
\centering
\resizebox{\columnwidth}{!}{%
\begin{tabular}{llrrrr}
\toprule
\textbf{Language} & \textbf{TTS system} &
\textbf{Acc. [CI]} & \textbf{BAcc.} & \textbf{F1} & \textbf{AUC} \\
\midrule
Assamese & Indic Parler-TTS & 69.5 [66.2, 72.7] & 70.6 & -- & 80.6 \\
Assamese & MMS-TTS          & 59.0 [57.1, 60.8] & 52.1 & -- & 50.0 \\
Bengali  & Indic Parler-TTS & 57.7 [55.3, 59.9] & 56.1 & -- & 55.1 \\
Bengali  & MMS-TTS          & 58.2 [56.3, 60.1] & 51.1 & -- & 53.8 \\
English  & Indic Parler-TTS & 49.4 [46.9, 51.7] & 45.3 & -- & 47.3 \\
English  & MMS-TTS          & 55.0 [52.9, 57.0] & 51.6 & -- & 50.8 \\
\bottomrule
\end{tabular}}
\caption{Human-to-TTS transfer for the 39-D MFCC acoustic baseline. The scaler and classifier are fit only on human Assamese vowels and applied directly to synthetic vowels. Bracketed values are family-bootstrap 95\% confidence intervals for accuracy.}
\label{tab:exp3_mfcc_transfer}
\end{table}

\subsection{Vowel-Level ATR Classification}
\label{sec:appendix_exp3_vowel}

Table~\ref{tab:exp3_vowel_full} reports accuracy, balanced accuracy,
macro-F1, ROC-AUC, and family-bootstrap confidence intervals for all
within-TTS and human-to-TTS conditions.

\begin{table*}[!ht]
\centering
\scriptsize
\setlength{\tabcolsep}{2.5pt}
\renewcommand{\arraystretch}{1.05}
\resizebox{\textwidth}{!}{%
\begin{tabular}{llrrrrrrrr}
\toprule
\multicolumn{2}{c}{} &
\multicolumn{4}{c}{\textbf{Within-TTS}} &
\multicolumn{4}{c}{\textbf{Human$\rightarrow$TTS}} \\
\cmidrule(lr){3-6}\cmidrule(lr){7-10}
\textbf{Language} &
\textbf{Model (layer)} &
\textbf{Acc. [CI]} &
\textbf{BAcc.} &
\textbf{F1} &
\textbf{AUC} &
\textbf{Acc. [CI]} &
\textbf{BAcc.} &
\textbf{F1} &
\textbf{AUC} \\
\midrule

\multicolumn{10}{l}{\textit{Indic Parler-TTS}} \\
\midrule
\multirow{4}{*}{Assamese}
& XLS-R-300m (L22)     & 96.4 [95.3, 97.5] & 96.5 & 96.4 & 98.8 & 63.7 [60.1, 67.1] & 65.9 & 63.1 & 80.8 \\
& MMS-300m (L22)       & 95.9 [94.8, 97.0] & 95.9 & 95.9 & 98.7 & 57.3 [53.2, 60.9] & 60.1 & 55.7 & 72.1 \\
& wav2vec2-large (L7)  & 95 [93.8, 96.1] & 94.9 & 94.9 & 98.3 & 61.5 [58, 64.8] & 64.1 & 60.5 & 71.2 \\
& HuBERT-large (L2)   & 95.1 [93.9, 96.2] & 95.1 & 95 & 98.3 & 71.4 [68.3, 74.6] & 70 & 70.1 & 76.5 \\
\addlinespace[1pt]

\multirow{4}{*}{Bengali}
& XLS-R-300m (L22)     & 96.4 [95.3, 97.6] & 96.4 & 96.4 & 99.3 & 56.5 [53.6, 59.3] & 56.3 & 56.2 & 62.4 \\
& MMS-300m (L22)       & 96.6 [95.2, 98.0] & 96.7 & 96.6 & 99.4 & 51.9 [48.8, 54.8] & 51.5 & 51.5 & 55.8 \\
& wav2vec2-large (L7)  & 95.8 [94.6, 96.9] & 95.8 & 95.7 & 99.2 & 52.4 [49.4, 55.4] & 52.7 & 52.3 & 57.6 \\
& HuBERT-large (L2)   & 95.8 [94.7, 97] & 95.8 & 95.8 & 99.1 & 61.9 [58.9, 65.3] & 58.7 & 56.4 & 54.2 \\
\addlinespace[1pt]

\multirow{4}{*}{English}
& XLS-R-300m (L22)     & 94.6 [93.3, 95.9] & 94.3 & 94.4 & 98.6 & 34.7 [32.2, 37.1] & 39.4 & 33.3 & 30.7 \\
& MMS-300m (L22)       & 94.5 [93.3, 95.7] & 94.3 & 94.3 & 98.5 & 36.4 [33.8, 39.0] & 40.8 & 35.4 & 35.3  \\
& wav2vec2-large (L7)  & 93.6 [92.2, 95] & 93.2 & 93.3 & 98.2 & 41.3 [38.5, 44] & 42.9 & 41.3 & 40.4 \\
& HuBERT-large (L2)   & 93.2 [91.8, 94.5] & 92.8 & 92.8 & 97.9 & 34.7 [32.8, 36.6] & 42.2 & 29.4 & 23.6 \\
\midrule

\multicolumn{10}{l}{\textit{MMS-TTS}} \\
\midrule
\multirow{4}{*}{Assamese}
&  XLS-R-300m (L22)     & 96.5 [95.5, 97.5] & 96.3 & 96.4 & 99.5 & 69.7 [67.4, 71.9] & 67.2 & 67.4 & 74.5 \\
& MMS-300m (L22)       & 96.2 [95.3, 97.2] & 96.1 & 96.1 & 99.5 & 67 [64.5, 69.5] & 62.9 & 62.4 & 71.3 \\
& wav2vec2-large (L7)  & 93.6 [92.3, 94.9] & 93.2 & 93.4 & 98.3 & 68 [64.9, 71.1] & 68.1 & 67.6 & 73.8  \\
& HuBERT-large (L2)    & 96.7 [95.6, 97.7] & 96.6 & 96.6 & 99.6 & 73.9 [71.6, 76.1] & 70.9 & 71.3 & 82.7 \\
\addlinespace[1pt]

\multirow{4}{*}{Bengali}
& XLS-R-300m (L22)     & 96.2 [94.5, 97.6] & 96.1 & 96.1 & 99.2 & 65.3 [62.6, 68.1] & 66.3 & 65.2 & 73.1 \\
& MMS-300m (L22)       & 96.7 [95.5, 97.9] & 96.7 & 96.6 & 99.5 & 62.2 [59.6, 64.7] & 62.8 & 62.0 & 68 \\
& wav2vec2-large (L7)  & 94.9 [93.5, 96.2] & 94.8 & 94.8 & 99 & 68 [65.4, 70.6] & 68.4 & 67.7 & 75.9 \\
& HuBERT-large (L2)    & 96.8 [95.7, 97.8] & 96.9 & 96.8 & 99.5 & 63.6 [60.9, 66.4] & 66.4 & 63.5 & 73.4 \\
\addlinespace[1pt]

\multirow{4}{*}{English}
& XLS-R-300m (L22)     & 88 [86.2, 89.7] & 87.7 & 87.6 & 94.9 & 60.1 [57.6, 62.6] & 54.6 & 51.6 & 61.6  \\
& MMS-300m (L22)       & 89.3 [87.5, 91.1] & 88.9 & 89.0 & 95.2 & 59 [56.3, 61.6] & 55.3 & 54.5 & 58.1 \\
& wav2vec2-large (L7)  & 87.4 [85.2, 89.5] & 86.8 & 87 & 94.2 & 61.3 [58, 64.5] & 60.5 & 60.4 & 63.4 \\
&  HuBERT-large (L2)    & 89.8 [88, 91.6] & 89.5 & 89.5 & 95.8 & 58.4 [55.1, 61.6] & 58.4 & 58 & 61.5  \\
\bottomrule
\end{tabular}%
}
\caption{Complete vowel-level ATR results for Experiment~3 at each model's peak human-speech ATR layer. All values are percentages. BAcc. denotes balanced accuracy, F1 denotes macro-F1, and bracketed values are family-bootstrap 95\% confidence intervals for accuracy.}
\label{tab:exp3_vowel_full}
\end{table*}

\subsection{Word-Level Harmony-Status Classification}
\label{sec:appendix_exp3_word}
Table~\ref{tab:exp3_word_full} reports the corresponding supplementary
word-level harmony-status results at each model's human-selected
word-level layer.

\begin{table*}[t]
\centering
\scriptsize
\setlength{\tabcolsep}{2.5pt}
\renewcommand{\arraystretch}{1.05}
\resizebox{\textwidth}{!}{%
\begin{tabular}{llrrrrrrrr}
\toprule
\multicolumn{2}{c}{} &
\multicolumn{4}{c}{\textbf{Within-TTS}} &
\multicolumn{4}{c}{\textbf{Human$\rightarrow$TTS}} \\
\cmidrule(lr){3-6}\cmidrule(lr){7-10}
\textbf{Language} &
\textbf{Model (layer)} &
\textbf{Acc.\ [CI]} &
\textbf{BAcc.} &
\textbf{F1} &
\textbf{AUC} &
\textbf{Acc.\ [CI]} &
\textbf{BAcc.} &
\textbf{F1} &
\textbf{AUC} \\
\midrule

\multicolumn{10}{l}{\textit{Indic Parler-TTS}} \\
\midrule
\multirow{4}{*}{Assamese}
& XLS-R-300m (L18)     & 91.9 [88.9, 94.5] & 91.9 & 91.9 & 96.0 & 54.9 [47.0, 61.9] & 54.8 & 48.3 & 60.9 \\
& MMS-300m (L6)        & 91.5 [88.2, 94.3] & 91.5 & 91.5 & 95.9 & 54.7 [48.1, 60.9] & 54.7 & 51.0 & 59.9 \\
& wav2vec2-large (L7)  & 88.6 [85.7, 91.5] & 88.6 & 88.6 & 95.5 & 50.8 [41.0, 59.5] & 50.7 & 39.3 & 62.7 \\
& HuBERT-large (L14)    & 91.1 [88.2, 93.7] & 91.1 & 91.1 & 96.0 & 52.1 [41.9, 61.1] & 52.0 & 38.2 & 52.1 \\
\addlinespace[1pt]

\multirow{4}{*}{Bengali}
& XLS-R-300m (L18)     & 97.8 [96.4, 98.9] & 97.8 & 97.8 & 99.4 & 61.9 [55.9, 67.7] & 61.9 & 61.7 & 66.5 \\
& MMS-300m (L6)        & 96.4 [94.6, 97.9] & 96.4 & 96.4 & 99.1 & 61.5 [55.0, 67.8] & 61.5 & 61.0 & 65.9 \\
& wav2vec2-large (L7)  & 94.0 [91.1, 96.4] & 94.0 & 94.0 & 98.6 & 55.8 [47.9, 63.4] & 55.8 & 52.3 & 62.4 \\
& HuBERT-large (L14)    & 95.0 [92.6, 97.0] & 95.0 & 95.0 & 99.2 & 54.8 [45.0, 63.5] & 54.9 & 43.6 & 58.9 \\
\addlinespace[1pt]

\multirow{4}{*}{English}
& XLS-R-300m (L18)     & 61.3 [58.3, 64.1] & 61.3 & 61.3 & 66.7 & 59.2 [53.3, 65.9] & 59.5 & 56.9 & 59.6 \\
& MMS-300m (L6)        & 60.2 [56.5, 63.9] & 60.2 & 60.2 & 66.5 & 51.7 [46.2, 57.6] & 51.7 & 51.4 & 54.7 \\
& wav2vec2-large (L7)  & 63.3 [60.3, 66.2] & 63.2 & 63.2 & 69.4 & 53.7 [48.9, 58.5] & 53.6 & 52.7 & 61.5 \\
& HuBERT-large (L14)    & 60.4 [57.1, 63.7] & 60.4 & 60.4 & 68.1 & 50.5 [40.3, 59.2] & 50.0 & 33.6 & 31.9 \\
\midrule

\multicolumn{10}{l}{\textit{MMS-TTS}} \\
\midrule
\multirow{4}{*}{Assamese}
& XLS-R-300m (L18)     & 95.9 [93.8, 97.7] & 95.9 & 95.9 & 99.1 & 55.7 [47.6, 63.7] & 55.7 & 49.7 & 69.6 \\
& MMS-300m (L6)        & 95.7 [93.5, 97.5] & 95.7 & 95.7 & 99.3 & 51.6 [42.1, 60.2] & 51.6 & 38.2 & 59.4 \\
& wav2vec2-large (L7)  & 94.9 [92.5, 96.7] & 94.9 & 94.9 & 98.8 & 50.4 [40.5, 59.1] & 50.4 & 36.1 & 59.8 \\
& HuBERT-large (L14)    & 94.1 [90.7, 96.7] & 94.1 & 94.1 & 98.7 & 52.8 [43.1, 61.6] & 52.8 & 39.3 & 69.7 \\
\addlinespace[1pt]

\multirow{4}{*}{Bengali}
& XLS-R-300m (L18)     & 98.4 [97.2, 99.5] & 98.4 & 98.4 & 99.8 & 61.8 [54.9, 68.9] & 61.8 & 61.5 & 66.6 \\
& MMS-300m (L6)        & 97.0 [94.5, 98.9] & 97.0 & 97.0 & 99.5 & 55.6 [48.2, 63.3] & 55.6 & 52.7 & 62.0 \\
& wav2vec2-large (L7)  & 96.1 [93.8, 98.2] & 96.1 & 96.1 & 99.4 & 58.9 [51.0, 66.8] & 58.9 & 57.5 & 65.2 \\
& HuBERT-large (L14)    & 96.1 [93.6, 98.1] & 96.1 & 96.1 & 99.2 & 66.5 [58.9, 73.2] & 66.5 & 65.9 & 72.1 \\
\addlinespace[1pt]

\multirow{4}{*}{English}
& XLS-R-300m (L18)     & 75.6 [71.1, 79.8] & 75.6 & 75.6 & 83.8 & 51.8 [44.9, 58.5] & 51.8 & 50.6 & 53.6 \\
& MMS-300m (L6)        & 78.6 [73.9, 82.9] & 78.6 & 78.6 & 86.3 & 52.2 [43.6, 60.6] & 52.2 & 44.1 & 57.1 \\
& wav2vec2-large (L7)  & 74.9 [69.9, 79.7] & 74.9 & 74.9 & 83.4 & 54.8 [47.9, 61.9] & 54.8 & 54.2 & 58.0 \\
& HuBERT-large (L14)    & 79.4 [75.0, 83.6] & 79.4 & 79.4 & 86.7 & 53.3 [46.0, 60.6] & 53.3 & 53.2 & 54.5 \\
\bottomrule
\end{tabular}%
}
\caption{Complete word-level harmony-status results for Experiment~3 at
each model's peak human-speech word-level layer. All values are percentages.
BAcc.\ denotes balanced accuracy, F1 denotes macro-F1, and bracketed
values are family-bootstrap 95\% confidence intervals for accuracy.}
\label{tab:exp3_word_full}
\end{table*}

\end{document}